\pdfoutput=1
\documentclass[twocolumn,11pt]{article}

\usepackage[utf8]{inputenc}
\usepackage[T1]{fontenc}
\usepackage[letterpaper, left=0.75in, right=0.75in, top=0.9in, bottom=1in, columnsep=0.25in]{geometry}
\usepackage{mathptmx}
\usepackage{graphicx}
\usepackage{booktabs}
\usepackage{array}
\usepackage{longtable}
\usepackage{caption}
\usepackage{hyperref}
\usepackage{tikz}
\usepackage{pgfplots}
\pgfplotsset{compat=1.17}
\usepackage{enumitem}
\usepackage{pifont}
\usepackage[numbers,sort&compress]{natbib}
\usepackage[capitalize,noabbrev]{cleveref}
\usetikzlibrary{arrows.meta, positioning, shapes.geometric, fit, backgrounds}

\definecolor{mydarkblue}{rgb}{0,0.08,0.45}
\hypersetup{
  colorlinks=true,
  linkcolor=mydarkblue,
  urlcolor=mydarkblue,
  citecolor=mydarkblue
}

\title{CPUTalks: Implementing Speech and Language Pipelines on CPU --- A Practitioner's Guide to On-Device Inference Without a GPU}
\author{Ayush Vyas \qquad Sagar Tamang \\[2pt] \textit{Independent Researchers}}
\date{}

\begin{document}
\maketitle

\begin{abstract}
Mobile and embedded CPUs are now fast enough to run voice activity detection, speech recognition, speaker verification, and small language models in real time, without a GPU or NPU delegate. This guide collects the practical techniques that make CPU-only inference viable for an always-on, privacy-preserving speech pipeline: cascaded detection so expensive models only run on real speech; conditional, mixed-strength audio cleaning rather than full denoising; model selection scored on CPU real-time factor and RAM, not accuracy alone; quantization and thread-count tuning for the actual chip a pipeline will run on; and routing identity decisions to a cheap, purpose-built classifier instead of an LLM. Each technique is explained from first principles and supported by two kinds of evidence: published research on speech enhancement, quantization, and small-model behavior, and real measurements from an end-to-end CPU-only pipeline (CPUTalks, built for a personal memory-capture application, Hemory), most of them measured on a mid-range Android phone and one (speaker verification) on x86 server hardware pending an on-device timing pass. Where the two disagree, or where a technique's benefit is still unverified on real (not simulated) conditions, this guide says so directly.
\end{abstract}

\section{Introduction}
\label{sec:intro}

A CPU-only constraint is not usually the engineering choice a team wants to make for a speech or language pipeline; it is usually the choice circumstances force. Three conditions, taken together, rule out depending on a GPU or NPU delegate:

\begin{itemize}[leftmargin=*,itemsep=2pt]
  \item \textbf{The pipeline must run in the background, continuously, without the user opening an app.} A foreground app can request exclusive GPU access when the user taps a button; a background service listening all day cannot assume the system will grant it an accelerator, and on many phones a sustained background GPU/NPU claim is power-gated or killed by the OS.
  \item \textbf{The target device is whatever phone the user already owns.} NPU toolchains fragment badly across vendors: a model quantized for one vendor's NPU delegate (Qualcomm's, Samsung's, MediaTek's) commonly does not run on another's, and maintaining three to five accelerator-specific export paths for one product is a real cost most teams will not pay.
  \item \textbf{Correctness must not depend on which accelerator happened to be available.} A GPU/NPU path and a CPU fallback path are two numerical implementations of the same model; they can and do disagree in their rare-case behavior (a token near the softmax boundary, a VAD threshold crossing), so a product that needs predictable behavior everywhere needs one inference path everywhere.
\end{itemize}

This guide is organized by pipeline stage, in the order audio actually flows through a capture-to-task system: voice activity detection, segmentation, conditional noise cleaning, automatic speech recognition (ASR) model selection, speaker verification, and on-device language-model filtering. Each section states the general principle, the research or engineering reasoning behind it, and --- where available --- what happened when the principle was tested end to end on a real phone.

\textbf{A note on the evidence in this guide.} Two kinds of claims appear below, and they are marked differently throughout: a \emph{principle} is a general engineering recommendation, supported by cited published research or by widely-replicated practice; a \emph{case result} is a specific measured number from one real system (CPUTalks, built for the Hemory application), reported with its test conditions and its own caveats, offered as evidence for the principle rather than as a universal benchmark. A case result from one phone, one test set, and one model version does not generalize automatically to another phone, test set, or model; this guide flags that limitation at each individual case result, not only here.

\section{Voice Activity Detection: A Cascade, Not a Model}
\label{sec:vad}

\textbf{Run the cheapest possible test first, and escalate only when it says ``maybe.''} An always-on VAD must classify every 20--30~ms frame, all day, so its amortized cost dominates battery life even if each individual check is cheap. The correct architecture is a cascade: a near-free signal-level test that exits immediately for silence (which is most of the day), a slightly more expensive frequency-band test for frames that pass the first gate, and a real pitch or periodicity check only for frames that pass both \cite{sohn1999vad}. General WebRTC and Silero VAD architectures follow the same cascade idea even where the top stage is a small neural network rather than hand-tuned signal processing.

\textbf{Gate on the speech band, not the full band, in noise.} A full-band energy gate is the natural first instinct, but in realistic background noise (traffic, a fan, a crowded room) noise energy below 300~Hz and above 4~kHz dilutes the full-band signal-to-noise ratio and can hide genuine speech from a level-only gate. Gating on the 300--4000~Hz speech band, with its own adaptive noise floor, recovers much of this loss \cite{itu1996g729b}, and subsequent speech-band-gating literature confirms the pattern.

\textbf{Let the pitch/voicing threshold scale with estimated SNR, and require temporal consistency.} A single fixed voicing threshold is either too strict (misses quiet, noisy speech) or too loose (false-triggers on periodic non-speech noise, e.g.\ an appliance hum). Scaling the threshold down as estimated noise increases, and requiring two or more consecutive frames to agree before calling a frame ``voiced,'' separates genuine vowel runs (which are temporally consistent) from isolated noise spikes (which are not).

\textbf{Track the noise floor with asymmetric adaptation --- fall fast, rise slowly --- and bound it with a minimum-statistics guard.} A floor that adapts upward as fast as it adapts downward will chase a sudden onset of pitched noise (a fridge compressor switching on) and classify it as speech indefinitely. A floor that rises slowly, bounded by the quietest level observed in the last several seconds, treats a new steady noise as speech only briefly before correctly re-classifying it as the new baseline.

CPUTalks implements exactly this cascade (80~Hz high-pass and full-band level check, speech-band gate, SNR-scaled pitch threshold with a two-frame consistency requirement, and a minimum-statistics noise floor with asymmetric adaptation) and measured the effect of moving from a naive full-band-gated version (v1) to this cascade (v2) on real and synthetic speech mixed with white, pink, and rumble noise at four SNR levels (\Cref{tab:vad}).

\begin{table}[t]
\centering
\small
\caption{Measured capture recall (ground-truth speech frames reaching a stored segment), naive full-band gate (v1) $\to$ speech-band cascade (v2).}
\label{tab:vad}
\begin{tabular}{llcccc}
\toprule
Speech & Noise & 20~dB & 10~dB & 5~dB & 0~dB \\
\midrule
real (36) & white & 93$\to$93 & 63$\to$90 & 4$\to$85 & 0$\to$67 \\
real & pink & 93$\to$92 & 67$\to$90 & 4$\to$85 & 0$\to$63 \\
real & rumble & 93$\to$95 & 74$\to$92 & 13$\to$90 & 0$\to$86 \\
TTS & white & 100$\to$100 & 93$\to$99 & 0$\to$96 & 0$\to$94 \\
\bottomrule
\end{tabular}
\end{table}

At 5~dB SNR, the naive gate kept only 4\% of real speech frames because the full-band level rose only $\sim$6~dB over noise, below its 9~dB margin requirement; the speech-band cascade recovered 85\%. False-audio cost (time per minute incorrectly classified as speech, on pure noise with no real speech) fell from 50.3~s/min to 4.4~s/min for a pitched noise onset.

\textbf{Scope.} This comparison is on simulated noise mixed with real and synthetic clean speech, not on noise recorded on a real phone microphone in a real room --- the gap between simulated and real-room performance is not yet measured in this case, and should not be assumed to be zero.

\section{Segmentation: Cut on Silence, Re-Stitch What the Hard Limit Breaks}
\label{sec:segmentation}

\textbf{A length-based hard cutoff will sometimes land inside a word; plan for it rather than ignore it.} Any practical segmenter needs a maximum segment length (otherwise one long monologue blocks the pipeline indefinitely), but a hard cutoff is blind to where words end. Two complementary fixes are standard: prefer cutting at a detected silence boundary over a mid-word hard cutoff whenever one is available within a short window, and treat a clip that was hard-cut (gap to its neighbor near zero) as a candidate for re-joining with its neighbor before recognition, since a model fed a half-word usually either drops it or hallucinates a wrong one.

\textbf{Retry an empty-seeming result with a short silence padding before concluding there is truly no speech.} Several ASR engines (both classical and transformer-based) perform worse at the very start or end of a buffer than in its middle, because of how their acoustic feature windows are constructed; a retry with 200--300~ms of silence prepended, applied only when the first pass returns empty or near-empty text, recovers a meaningful share of otherwise-lost clips at a small, conditional cost.

CPUTalks measured this retry on 168 utterances deliberately cut mid-word at the segmenter's 30-second hard limit: the uncut baseline returned completely empty text on 9 of 168 clips with 9.77\% of words lost or wrong overall; always prepending 0.3~s of silence eliminated every empty result and reduced lost/wrong words to 8.01\%; prepending 0.6~s improved further to 7.67\%, but at the cost of extra latency on every clip. Restricting the retry to only clips whose first pass came back empty achieved 6.08\% lost/wrong words with zero empty results and the lowest added cost, because it does not pay the retry's latency tax on clips that already succeeded.

\section{Conditional Noise Cleaning: Mix, Do Not Fully Denoise}
\label{sec:noiseclean}

\textbf{Speech enhancement trained to maximize a perceptual-quality or SNR metric frequently hurts downstream ASR accuracy}, because the enhancer introduces artifacts the recognizer was never trained to be robust against. This is one of the more counterintuitive and well-replicated findings in the recent ASR literature: full-strength denoising, evaluated purely by ear or by a signal metric, looks like an improvement, but evaluated by downstream word error rate it is frequently a regression \cite{iwamoto2022artifacts}. The same pattern holds for audio-separation preprocessing ahead of Whisper on noisy Bengali and English speech, where word and character error rates rose in every configuration tested, across five Whisper variants \cite{islam2026sepasr}.

\textbf{When cleaning does help, mix the cleaned signal back with the original (``observation adding'') rather than replacing it outright.} The mechanism behind this is that most of the enhancer's benefit (removing stationary background noise) and most of its harm (introducing non-stationary artifacts the recognizer has not seen) scale differently with mix ratio; a partial mix retains much of the benefit while diluting the artifact's effect on the recognizer's acoustic features below the point where it changes the decoded output.

\textbf{Gate cleaning on a cheap, no-model noise estimate, and skip it entirely on clean audio.} Because full-strength and even mixed cleaning cost real CPU time (an enhancer model inference per clip), and because cleaning does nothing useful on audio that is already clean, the correct default is to measure an audio clip's own loudness dynamic range (a simple percentile-based calculation needing no model) and run the enhancer only below a measured threshold.

CPUTalks tested three cleaning strategies against an unmodified baseline, across eight conditions (clean room, quiet, three cafeteria noise levels, traffic, kitchen, and a far microphone), scored by word error rate on the production recognizer of the time (\Cref{tab:noiseclean}).

\begin{table}[t]
\centering
\small
\caption{Noise-cleaning strategy comparison, WER (\%) by condition.}
\label{tab:noiseclean}
\begin{tabular}{lcccc}
\toprule
Strategy & clean & cafe5 & cafe0 & far mic \\
\midrule
raw (none) & 5.9 & 13.8 & 27.6 & 20.8 \\
\textbf{50\% mix} & 5.9 & 11.8 & 23.6 & 19.8 \\
full-strength & 6.5 & 15.5 & 31.9 & 23.3 \\
spectral-gate & 11.7 & 20.7 & 42.4 & 34.0 \\
\bottomrule
\end{tabular}
\end{table}

The 50\% conditional mix was the only strategy that improved WER in noise without measurably hurting clean or quiet audio; full-strength denoising and an off-the-shelf spectral gate both made every condition at least as bad, and the spectral gate roughly doubled error on already-clean speech. The conditional-mix result carries a 95\% confidence interval of $-$0.94 points ($-$1.32 to $-$0.61) overall, excluding zero. On-phone cost of the cleaning stage itself was measured at 0.40--0.45$\times$ real time (triple the recognizer's own 0.20$\times$ real time cost), which is the direct reason this technique must be gated to noisy clips only rather than applied universally.

\textbf{Scope.} These numbers were measured against one specific recognizer; re-measurement against a newer, replacement recognizer was still an open item at time of writing --- a cleaning strategy's benefit is tied to the specific recognizer it was tuned against, and should be re-validated whenever the recognizer changes.

\section{ASR Model Selection for CPU: Score Real-Time Factor and RAM Alongside WER}
\label{sec:asr-selection}

\textbf{Evaluate every candidate model in the exact feeding shape the production pipeline will actually use, not only on whole, hand-trimmed benchmark clips.} This is the single highest-leverage methodology point in this guide. A model's accuracy on a clean, complete utterance (the shape of most public benchmarks) can differ enormously from its accuracy on the hard-cut, chunked, re-joined audio a real continuous-capture segmenter produces, and the size of that gap frequently exceeds the accuracy gap between the candidate models themselves.

CPUTalks's own ASR selection test demonstrates this directly. A single candidate model (the then-incumbent, a 0.6-billion-parameter transducer) was scored three ways on the same 983 real clips: as whole, uncut utterances; cut into hard 5-second chunks (the shape the production segmenter actually produces); and the same chunks with a short silence lead-in (\Cref{tab:feedshape}).

\begin{table}[t]
\centering
\small
\caption{One model's WER under three feeding shapes, same audio.}
\label{tab:feedshape}
\begin{tabular}{lcc}
\toprule
Feeding method & WER & 95\% CI \\
\midrule
Whole clip (reference) & 2.25\% & 1.51--3.65\% \\
Cut into 5~s chunks & \textbf{10.03\%} & 6.88--12.38\% \\
Chunks + 0.3~s lead-in & 7.36\% & 5.78--9.18\% \\
\bottomrule
\end{tabular}
\end{table}

A single model's error rate more than quadrupled purely from the feeding shape --- a far larger swing than the differences later measured between seven competing model families on the same chunked test, which spanned roughly 3.7\% to 13.6\% WER. Evaluating candidate models only on whole-clip benchmarks here would have arrived at the right choice without any principled reason to trust it; evaluating them on a feeding shape that does not match production can and does flip the ranking.

\textbf{Score candidates on a joint table of WER, peak RAM, and CPU real-time factor, not WER alone.} A model that is 0.5 points more accurate but needs 1.2~GB of RAM on a 3--6~GB phone, or runs at 2$\times$ real time instead of 0.3$\times$, may be the wrong production choice even when it wins on accuracy, because RAM pressure risks the OS killing a background process and a slow real-time factor directly costs battery and user-visible latency.

\begin{figure*}[t]
\centering
\begin{tikzpicture}
\begin{axis}[
  width=0.85\textwidth, height=6cm,
  ybar, bar width=14pt,
  ymin=0, ymax=15,
  ylabel={WER on 5~s chunks (\%)},
  symbolic x coords={A,B,C,D,E-int5,E-fp16,F},
  xtick=data,
  x tick label style={font=\scriptsize},
  y tick label style={font=\scriptsize},
  ylabel style={font=\small},
  nodes near coords, nodes near coords style={font=\scriptsize},
  axis line style={draw=black!60}, tick style={draw=black!60},
  enlarge x limits=0.08
]
\addplot[fill=black!25, draw=black] coordinates {
  (A,3.72) (B,4.50) (C,5.33) (D,5.82) (E-int5,10.03) (E-fp16,10.05) (F,13.57)
};
\end{axis}
\end{tikzpicture}
\caption{The same seven-model comparison as \Cref{tab:sevenmodel}, visualized. Model A (lowest WER, 484~MB RAM) was selected; the then-incumbent, Model~E, is over 2.5$\times$ worse on this chunked feeding shape despite being competitive on whole-clip benchmarks (\Cref{sec:asr-selection}).}
\label{fig:sevenmodel}
\end{figure*}
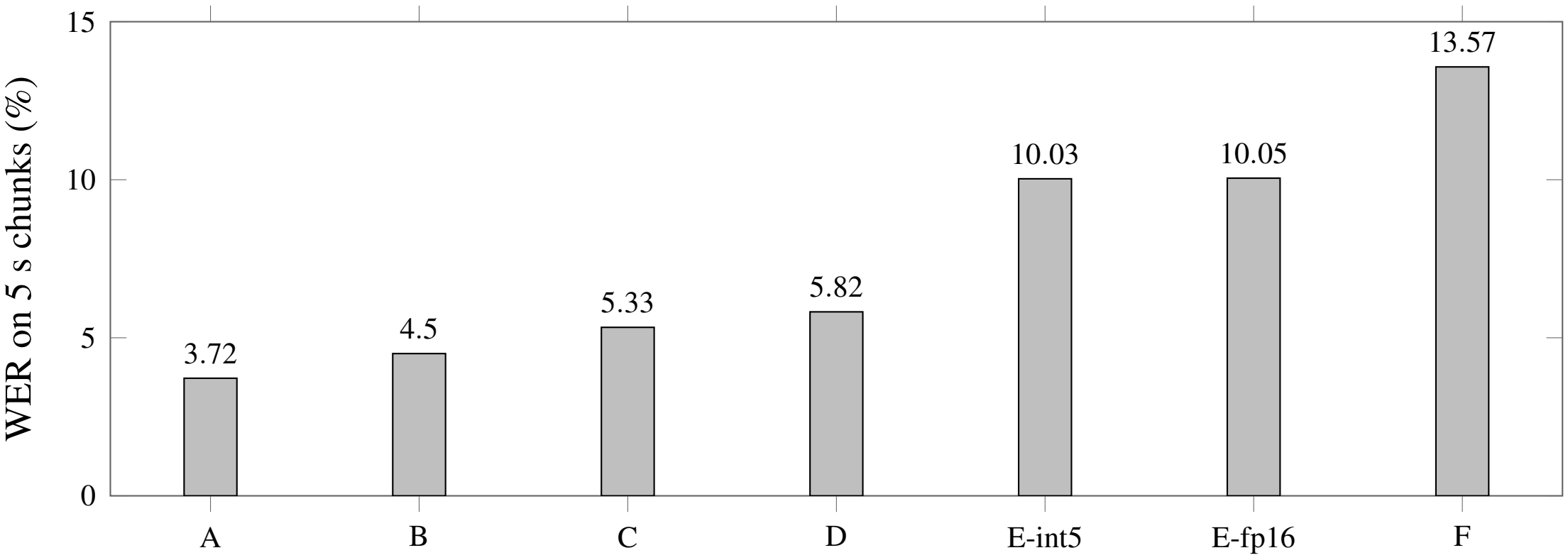

The same CPUTalks evaluation scored seven candidate models jointly on chunked WER, peak RAM, and file size (\Cref{tab:sevenmodel}, \Cref{fig:sevenmodel}).

\begin{table*}[t]
\centering
\small
\caption{Seven-model comparison, WER (\%) on 5~s chunks, with RAM and size.}
\label{tab:sevenmodel}
\begin{tabular}{clccc}
\toprule
Rank & Model & 5~s chunks WER & Peak RAM & File size \\
\midrule
1 & Model A (0.45B, int8) & \textbf{3.72} & 484~MB & 386--623~MB \\
2 & Model B (0.47B, CTC) & 4.50 & \textbf{439~MB} & \textbf{279~MB} \\
3 & Model C (0.11B, CTC) & 5.33 & 355~MB & 90--135~MB \\
4 & Model D (0.6B) & 5.82 & 1{,}404~MB & 158~MB \\
5 & Model E (0.6B, int5, then-incumbent) & 10.03 & 773~MB & 539~MB \\
6 & Model E (0.6B, fp16) & 10.05 & 1{,}180~MB & 1{,}237~MB \\
7 & Model F (0.25B) & 13.57 & 557~MB & 305~MB \\
\bottomrule
\end{tabular}
\end{table*}

Model names are anonymized here to keep this guide general rather than a vendor comparison; the underlying case study names them explicitly. Note the file-size/RAM relationship is not monotonic with parameter count once quantization format differs: the smallest model by parameters (Model F) was not the smallest in deployed RAM, because RAM is driven by activation buffers and runtime overhead as much as by weight count.

\textbf{Count hidden failure modes (silent empty output on real speech; hallucinated output on silence) separately from aggregate WER}, because they average out in a WER score but matter enormously for a product. A model that returns empty text on genuine speech loses that content permanently in an always-on pipeline with no human in the loop to notice and retry; a model that hallucinates plausible-sounding text on pure silence or noise can insert content a user never said, which is a correctness failure WER does not penalize proportionally to its real cost.

Of 1{,}604 chunks in the same test, the then-incumbent model returned empty text on 107 chunks that genuinely contained speech, versus 4 for the top-ranked alternative; the top-ranked alternative in turn hallucinated text on 15 of the silent chunks, versus 4 for the incumbent and 0 for a CTC-based alternative. Different model families fail in different, non-interchangeable ways; a product should decide which failure mode it can tolerate less rather than assume one dominates.

\textbf{Quantization to int8 is close to free in accuracy for modern transducer and CTC ASR architectures, and is close to mandatory for CPU deployment.} The RAM and compute savings from int8 (versus fp16 or fp32) are large enough that a production pipeline should default to it; the accuracy cost, measured across several architectures in recent literature and in the case study above (where int8 and fp16 builds of the same 0.6B model differed by only 0.02 points of WER), is generally within noise.

\textbf{Test a silence lead-in or other feeding-shape fix per model, not once for the whole pipeline.} A fix that helps one model's chunked accuracy can hurt another's. In the case study, the 0.3~s silence lead-in improved the then-incumbent's chunked WER from 10.03\% to 7.36\%, but worsened the eventual winning model's chunked WER from 3.72\% to 5.30\% --- the same input transformation had opposite signs on two different models, and a pipeline that applied the fix universally (tuned on one model, then kept when the model was swapped) would have silently regressed.

\section{Thread Count and Quantization: Tune for the Chip, Not for the Lab Machine}
\label{sec:threads}

\textbf{More CPU threads is not always faster, and the optimum is chip- and model-specific.} Thread-level parallelism on a mobile SoC runs into memory-bandwidth contention and scheduler overhead well before it runs into core-count limits, especially on the mix of big and little cores common in mid-range ARM chips; the only reliable way to find the right thread count is to measure on the actual target device, not to assume more is better.

A fine-tuned speech model in the CPUTalks pipeline was measured at three thread counts on the same mid-range Android phone, on the identical 7.16-second clip, with the model already warm in memory (\Cref{tab:threads}).

\begin{table}[t]
\centering
\small
\caption{On-phone decode time by thread count, same model and clip.}
\label{tab:threads}
\begin{tabular}{lcc}
\toprule
Threads & Time (loaded) & $\times$ real time \\
\midrule
\textbf{2} & \textbf{6{,}514~ms} & \textbf{0.91$\times$} \\
4 & 7{,}368~ms & 1.03$\times$ \\
8 & $\approx$7{,}170~ms & $\approx$1.0$\times$ \\
\bottomrule
\end{tabular}
\end{table}

Two threads was fastest; four and eight threads were both slower than two, almost certainly because this chip's additional cores beyond a small number are efficiency (``little'') cores whose scheduling overhead outweighs their added throughput for this workload. A pipeline that assumed ``use all available cores'' without measuring would have shipped a slower configuration than the one found by testing.

\section{Speaker Verification as an Identity Gate: Keep It Out of the Language Model}
\label{sec:speaker}

\textbf{When a pipeline must decide whose speech it is hearing, use a purpose-built speaker-embedding classifier, not a language model's judgment of the transcript's content.} A language model asked ``is this the device owner speaking, or someone else?'' is being asked a question about acoustic identity using only text as evidence, which is the wrong modality for the question; a dedicated speaker-embedding model (trained explicitly to separate speaker identity from content) is both cheaper to run and fundamentally better suited to the task.

This was tested directly in the CPUTalks pipeline: a small, instruction-tuned language model (Gemma 4 E2B, with its internal reasoning step disabled for speed and determinism) was asked to judge task ownership directly from transcript text, with no acoustic signal. Given no name hints, it answered ``other'' (i.e., not the device owner) only once across 194 real candidate statements, regardless of actual speaker. Offering candidate speaker names as extra context improved its owner-attribution accuracy somewhat (31 wrongly-attributed tasks fell to 23), but worsened overall task quality, because the same prompt change also let more genuinely wrong tasks survive its filter. The pipeline's own conclusion, independently reached, was that owner should come from the voice, not from the language model. A dedicated speaker-embedding classifier (CAM++, 29~MB, run via a pure-Rust CPU inference runtime) was measured separately on the AMI meeting corpus at three microphone distances and clip durations (\Cref{tab:speaker}).

\begin{table*}[t]
\centering
\small
\caption{Speaker verification error rates by microphone distance and clip duration (CAM++ embedding).}
\label{tab:speaker}
\resizebox{\textwidth}{!}{%
\begin{tabular}{llcccc}
\toprule
Condition & Duration & EER & EER (same-room) & Owner missed & ``Me, sure'' on impostor \\
\midrule
near (headset) & 2~s & 0.5\% & 1.0\% & 0.5\% & 0.7\% \\
near & 5~s & 0.0\% & 0.0\% & 0.0\% & 1.0\% \\
far (table mic) & 2~s & 2.0\% & 2.0\% & 1.0\% & 0.2\% \\
far & 5~s & 0.0\% & 0.0\% & 0.0\% & 0.7\% \\
pocket (simulated) & 2~s & 5.1\% & 6.6\% & 4.6\% & 0.3\% \\
pocket & 5~s & 1.6\% & 2.2\% & 0.0\% & 2.9\% \\
\bottomrule
\end{tabular}%
}
\end{table*}

Longer clips (5~s versus 2~s) consistently lowered error rates across every microphone condition, which is the expected behavior of an embedding model averaging out more acoustic evidence; a pipeline can trade latency for accuracy here by choosing its decision window length. On a held-out speaker fold not seen during threshold tuning, the hardest condition (pocket audio, 5-second clips) exceeded a 3\% target false-acceptance rate at 4.4\%, illustrating that a threshold tuned on a small speaker pool (eight speakers in this case) should be re-validated as the pool grows, and a design decision to widen the threshold trades lower false acceptance for more legitimate-owner clips marked uncertain.

\textbf{Scope.} This evaluation ran on CPU but on x86 server hardware, not yet timed on the target phone's ARM CPU --- speed and RAM on the actual deployment chip remain to be measured, even though the ARM build was confirmed to compile.

\section{On-Device Language Models: Disable Chain-of-Thought for Latency-Sensitive Filtering, and Verify the Fix per Model Size}
\label{sec:llm}

\textbf{A small on-device language model's default behavior (especially chain-of-thought reasoning) may be tuned for benchmark performance, not for the latency and determinism a production filter needs}, and should be explicitly tested rather than assumed correct out of the box. Many current small instruction-tuned models ship with reasoning/thinking modes on by default, which costs tokens, latency, and --- for a CPU-only deployment where every extra generated token is real wall-clock time --- can be the difference between a usable and unusable filter.

CPUTalks tried the smallest practical candidate for a background task-filtering model (a 270-million-parameter model) with its default chain-of-thought behavior enabled, and it failed outright: it answered ``mine'' (i.e., every detected task belongs to the device owner) for all 194 test candidates regardless of actual transcript content, including clips of television commentary with no real tasks at all. Moving to a larger candidate (Gemma 4 E2B) and explicitly disabling its internal reasoning step was the decisive fix (\Cref{tab:cot}).

\begin{table*}[t]
\centering
\small
\caption{Effect of disabling chain-of-thought reasoning in a small on-device LLM filter.}
\label{tab:cot}
\resizebox{\textwidth}{!}{%
\begin{tabular}{lccccc}
\toprule
Configuration & Kept ($\ge$95\% target) & Removed ($\ge$50\% target) & Others' tasks as mine & TV-transcript invented tasks & F1 \\
\midrule
rule-based filter only (floor) & --- & --- & 31 & 21 & 60.6 \\
LLM filter, reasoning on & 88.3\% & 36.1\% & 16 & 8 & 61.1 \\
\textbf{LLM filter, reasoning off} & \textbf{99.0\%} & \textbf{41.0\%} & 31 & \textbf{2} & \textbf{66.9} \\
\bottomrule
\end{tabular}%
}
\end{table*}

Disabling reasoning simultaneously improved the model's reliability (fewer correct candidates wrongly discarded) and its precision (far fewer invented tasks on content that was never a real task), while also being the faster configuration --- a case where the ``more capable''-seeming default mode was strictly worse on every axis that mattered for this use.

\textbf{Test the reasoning-on and reasoning-off configurations of any small instruction-tuned model explicitly before choosing one; do not assume the mode that scores better on general benchmarks is better for a narrow, latency-sensitive filtering task.}

\textbf{Route identity, not just content judgments, away from the language model even when it appears to have the relevant text available.} The same experiment found that even in its best (reasoning-off) configuration, the language model could not reliably separate ``the device owner said this'' from ``someone else said this'' using transcript content alone --- reinforcing the recommendation of \Cref{sec:speaker} that identity decisions belong to an acoustic classifier, with the language model restricted to judging content (is this really a task? what is the due date?) rather than who said it. The same tradeoff shows up elsewhere: an interpretable, deterministic interface can outperform an opaque similarity-based one even when the opaque one gets more iterations to compensate \cite{tamang2026read}.

\section{A Composite Architecture}
\label{sec:composite}

\begin{figure*}[t]
\centering
\begin{tikzpicture}[
  node distance=0.38cm,
  every node/.style={font=\sffamily},
  box/.style={rectangle, draw=black, rounded corners=2pt, align=center,
    text width=9.6cm, minimum height=0.9cm, font=\sffamily\small, fill=black!4},
  tag/.style={font=\scriptsize\bfseries\sffamily, text=black, inner sep=2pt},
  arrow/.style={-{Stealth[length=2.4mm, width=1.8mm]}, thick, draw=black},
  lbl/.style={font=\scriptsize\sffamily\itshape, text=black!65}
]

\node[box] (mic) {\textbf{Microphone} \scriptsize(16~kHz mono)};
\node[tag, above=0pt of mic.north east, anchor=south east, xshift=-2pt, yshift=1pt] {CAPTURE};

\node[box, below=of mic] (vad) {
  \textbf{Cheap VAD cascade} \scriptsize(\Cref{sec:vad})\normalsize: level gate $\to$ speech-band gate $\to$ SNR-scaled pitch check --- near-zero cost when quiet
};
\node[tag, above=0pt of vad.north east, anchor=south east, xshift=-2pt, yshift=1pt] {FILTER};

\node[box, below=of vad] (gate) {
  \textbf{Neural speech gate}: small model drops clips that are loud/pitched but not speech
};
\node[tag, above=0pt of gate.north east, anchor=south east, xshift=-2pt, yshift=1pt] {FILTER};

\node[box, below=of gate] (clean) {
  \textbf{Conditional cleaning} \scriptsize(\Cref{sec:noiseclean})\normalsize: below a measured noise threshold $\to$ partial mix with a denoised copy
};
\node[tag, above=0pt of clean.north east, anchor=south east, xshift=-2pt, yshift=1pt] {FILTER};

\node[box, below=of clean] (asr) {
  \textbf{ASR model}: chosen by WER + RAM + real-time factor on the pipeline's own feeding shape \scriptsize(\Cref{sec:asr-selection})\normalsize; int8 quantized, thread count tuned per chip
};
\node[tag, above=0pt of asr.north east, anchor=south east, xshift=-2pt, yshift=1pt] {MODEL};

\node[box, below=of asr] (correct) {
  \textbf{Text-level correction}: cheap, non-model fixes for known recognizer failure classes
};
\node[tag, above=0pt of correct.north east, anchor=south east, xshift=-2pt, yshift=1pt] {FILTER};

\node[box, below=of correct] (speaker) {
  \textbf{Speaker verification} \scriptsize(\Cref{sec:speaker})\normalsize: dedicated embedding classifier decides identity --- never the language model
};
\node[tag, above=0pt of speaker.north east, anchor=south east, xshift=-2pt, yshift=1pt] {IDENTITY};

\node[box, below=of speaker] (llm) {
  \textbf{Small on-device LLM}: structures and filters content only (not identity); reasoning mode explicitly chosen by measurement
};
\node[tag, above=0pt of llm.north east, anchor=south east, xshift=-2pt, yshift=1pt] {MODEL};

\node[box, below=of llm] (out) {\textbf{Structured output} \scriptsize(task, memory, due date)};
\node[tag, above=0pt of out.north east, anchor=south east, xshift=-2pt, yshift=1pt] {STORE};

\draw[arrow] (mic) -- (vad);
\draw[arrow] (vad) -- node[lbl, right=1pt] {speech-like frames} (gate);
\draw[arrow] (gate) -- node[lbl, right=1pt] {clip judged speech} (clean);
\draw[arrow] (clean) -- (asr);
\draw[arrow] (asr) -- node[lbl, right=1pt] {text} (correct);
\draw[arrow] (correct) -- (speaker);
\draw[arrow] (speaker) -- (llm);
\draw[arrow] (llm) -- (out);

\end{tikzpicture}
\caption{A composite CPU-only speech-to-task architecture, labeled by stage category: capture, cheap filtering (no large model), learned models (ASR, LLM), identity (kept separate from the language model, \Cref{sec:speaker}), and storage. Assembled from the principles in each numbered section above.}
\label{fig:pipeline}
\end{figure*}
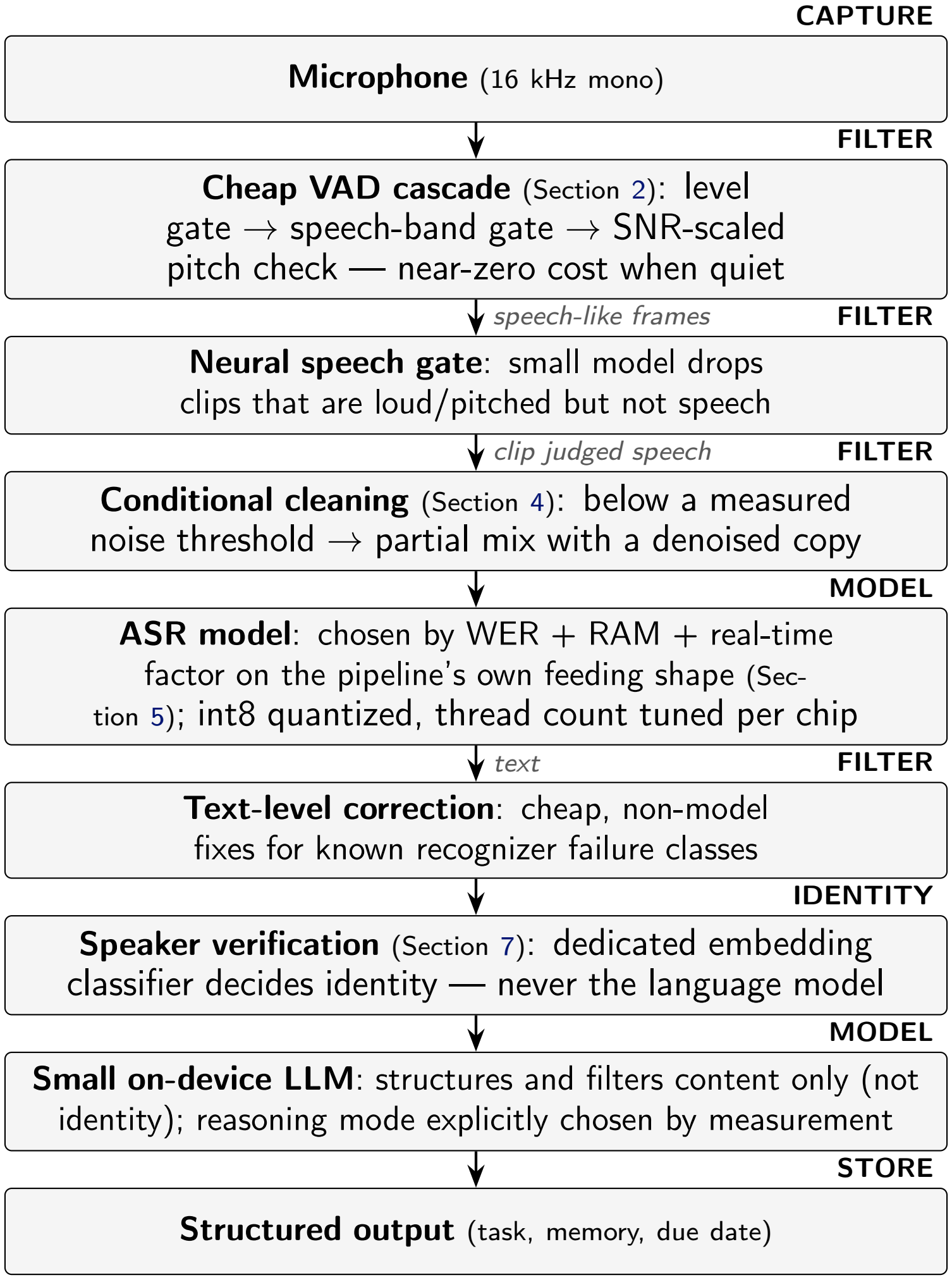

Putting the preceding sections together, a CPU-only, always-on speech-to-task pipeline following these principles looks like \Cref{fig:pipeline}: audio passes through a cheap signal-processing VAD cascade (\Cref{sec:vad}) that costs almost nothing in a quiet room; only frames that pass are segmented and handed to a small neural speech gate to drop confidently-non-speech clips (motor hums, appliance beeps) before any expensive model runs; clips below a measured noisiness threshold are mixed with a partially-denoised version rather than replaced outright (\Cref{sec:noiseclean}); the resulting audio reaches an ASR model chosen by joint WER/RAM/real-time-factor evaluation on the pipeline's own feeding shape, quantized to int8, with thread count tuned per target chip (\Cref{sec:asr-selection}); the recognized text passes through a cheap, non-model correction stage for known failure classes (name mishearing, et cetera); a dedicated speaker-embedding classifier, not the language model, decides whose speech this was (\Cref{sec:speaker}); and a small, explicitly configured (chain-of-thought disabled, as needed) language model filters and structures the final output, restricted to judging content rather than identity.

\section{What Is Not Yet Settled}
\label{sec:limitations}

This guide's recommendations are strongest where a principle is supported both by published research and by a measured case result; several important questions remain open, and are listed here rather than implied to be solved.

\begin{itemize}[leftmargin=*,itemsep=2pt]
  \item \textbf{Simulated versus real acoustic conditions.} Every noise, quiet, and pocket condition in the case-study evidence above is simulated --- digitally mixed noise or digital attenuation, not audio recorded by a real phone microphone in a real noisy room or an actual pocket. The gap between simulated and real-room performance for VAD recall, noise-cleaning benefit, and speaker-verification accuracy is, at the time of writing, unmeasured.
  \item \textbf{Cross-chip generalization of thread-count tuning.} The thread-count result in this guide is specific to one chip; the general principle (measure, do not assume) is robust, but the specific optimal count is not transferable to a different SoC without re-measurement.
  \item \textbf{Noise-cleaning benefit tied to a specific recognizer.} As noted in \Cref{sec:noiseclean}, a cleaning strategy's measured benefit was established against one ASR model and had not yet been re-validated against a newer replacement model at the time of writing --- a general risk whenever a pipeline's ASR model is upgraded independently of its signal-processing stages.
  \item \textbf{Speaker verification on the actual target chip.} The CAM++ speaker-verification numbers in \Cref{sec:speaker} were measured on x86 server hardware; an ARM build was confirmed to compile but not yet timed for speed, RAM, or battery cost on a phone.
  \item \textbf{Small speaker and test-set sizes.} The speaker-verification case result draws on eight speakers from one meeting corpus; the ASR selection case result draws on under a thousand clips. Both are adequate to demonstrate the principles above, but neither is a substitute for a larger validation before a high-stakes deployment decision.
\end{itemize}

\section{Conclusion}
\label{sec:conclusion}

A CPU-only constraint, approached correctly, costs less accuracy than intuition suggests and buys real engineering simplicity: one numerical path to validate, no accelerator-specific export pipelines, and predictable behavior on whatever device the user owns. The techniques in this guide --- a signal-processing cascade ahead of any model, conditional rather than full-strength audio cleaning, model selection scored on the pipeline's own feeding shape rather than a clean benchmark, explicit per-chip thread tuning, and routing identity decisions away from the language model that only sees text --- are individually well-supported in the literature and, where tested end to end in a real CPU-only pipeline, held up under measurement. The clearest remaining gap, repeated across nearly every section of this guide, is the move from simulated test conditions to real acoustic recordings on real target hardware; that gap, more than any remaining choice of model or architecture, is where the next round of validation work in this area should go.

\section*{Author Contributions}

A.V.\ led the writing of this guide and the engineering case studies drawn from the CPUTalks/Hemory pipeline. S.T.\ contributed to review and framing.

\bibliographystyle{unsrtnat}
\bibliography{cputalks}

@article{sohn1999vad,
  title   = {A statistical model-based voice activity detection},
  author  = {Sohn, Jongseo and Kim, Nam Soo and Sung, Wonyong},
  journal = {IEEE Signal Processing Letters},
  year    = {1999},
  volume  = {6},
  number  = {1},
  pages   = {1--3},
  doi     = {10.1109/97.736233}
}

@misc{itu1996g729b,
  title        = {A silence compression scheme for G.729 optimized for terminals conforming to Recommendation V.70},
  author       = {{ITU-T}},
  year         = {1996},
  howpublished = {ITU-T Recommendation G.729, Annex B}
}

@inproceedings{iwamoto2022artifacts,
  title     = {How Bad Are Artifacts?: Analyzing the Impact of Speech Enhancement Errors on ASR},
  author    = {Iwamoto, Kazuma and Ochiai, Tsubasa and Delcroix, Marc and Ikeshita, Rintaro and Sato, Hiroshi and Araki, Shoko and Katagiri, Shigeru},
  booktitle = {Interspeech 2022},
  year      = {2022},
  eprint    = {2201.06685},
  archiveprefix = {arXiv},
  url       = {https://arxiv.org/abs/2201.06685}
}

@misc{islam2026sepasr,
  title         = {When Audio Separation Hurts Zero-Shot ASR: Evaluating SAM-Audio with Whisper on Bengali and English Speech},
  author        = {Islam, Akif and Nahar, Raufun and Hamid, Md. Ekramul},
  year          = {2026},
  eprint        = {2603.04710},
  archiveprefix = {arXiv},
  primaryclass  = {cs.SD},
  url           = {https://arxiv.org/abs/2603.04710}
}

@misc{tamang2026read,
  title         = {Beyond Top-K: Replacing Black-Box Retrieval with Interpretable Agentic Operations},
  author        = {Tamang, Sagar and Vyas, Ayush and Hazarika, Tabarakul},
  year          = {2026},
  eprint        = {2608.06305},
  archiveprefix = {arXiv},
  url           = {https://arxiv.org/abs/2608.06305}
}

\end{document}